\documentclass[11pt]{article}

\newif\iffinalversion
\finalversiontrue

\usepackage{caesura}

\iffinalversion
  
\else
  
\fi

\newcommand{\caesura}{\textsc{Caesura}}

\newcommand{\rVocabGPT}{50\,257}        %
\newcommand{\rVocabCyr}{8\,000}         %
\newcommand{\rVocabTotal}{58\,260}      %
\newcommand{\rLettersRu}{33}            %
\newcommand{\rLettersKk}{9}             %
\newcommand{\rTokCharRu}{0.285}         %
\newcommand{\rTokCharKk}{0.253}         %
\newcommand{\rTokCharEn}{0.227}         %
\newcommand{\rTokCharKkGPT}{1.22}       %
\newcommand{\rPhonPerWord}{24}          %
\newcommand{\rMaxText}{128}             %
\newcommand{\rPDropLang}{0.2}           %
\newcommand{\rInitNoise}{0.02}          %
\newcommand{\rPDropTxt}{0.15}           %
\newcommand{\rPDropLvl}{0.2}            %
\newcommand{\rPAugPrm}{0.5}             %
\newcommand{\rLvlCut}{6.67}             %

\newcommand{\rGLvl}{3}                  %
\newcommand{\rGTxt}{1.5}                %
\newcommand{\rDefLevel}{1}              %
\newcommand{\rPauseLimit}{10}           %
\newcommand{\rTemp}{0.8}                %
\newcommand{\rTopK}{250}                %

\newcommand{\rPauseMin}{0.12}           %
\newcommand{\rPauseKeep}{60}            %
\newcommand{\rPauseClips}{346\,155}     %
\newcommand{\rPauseHours}{743.4}        %
\newcommand{\rHoursEn}{852.5}           %
\newcommand{\rItemsEn}{541\,977}        %
\newcommand{\rItemsEnLvl}{529.7\,k}     %

\newcommand{\rHoursRu}{416.4}           %
\newcommand{\rItemsRu}{160\,800}        %
\newcommand{\rValRu}{3\,170}            %
\newcommand{\rHoursKkYT}{475}           %
\newcommand{\rItemsKkYT}{137\,407}      %
\newcommand{\rHoursKkYTDia}{43}         %

\newcommand{\rEpisodesKk}{777}          %
\newcommand{\rHoursKkRaw}{961.0}        %
\newcommand{\rCERmax}{0.3}              %
\newcommand{\rHoursKkLive}{716.5}       %
\newcommand{\rHoursKkLiveTrain}{697.9}  %
\newcommand{\rItemsKkLiveTrain}{286\,030} %
\newcommand{\rItemsKkLive}{293\,836}    %
\newcommand{\rValKkLive}{7\,803}        %
\newcommand{\rFillKkLive}{2.51}         %
\newcommand{\rDotGap}{0.35}             %
\newcommand{\rDotsPerHundred}{12.8}     %
\newcommand{\rValMod}{50}               %

\newcommand{\rFillTexts}{12\,000}       %

\newcommand{\rFillVoices}{23}           %
\newcommand{\rFillKept}{9\,211}         %

\newcommand{\rFillHours}{16.9}          %

\newcommand{\rFillWerEn}{0.10}          %
\newcommand{\rFillWerRu}{0.15}
\newcommand{\rFillWerKk}{0.25}
\newcommand{\rFillUtmosEn}{3.3}         %
\newcommand{\rFillUtmosRu}{2.5}
\newcommand{\rFillUtmosKk}{2.2}
\newcommand{\rFillHeard}{14--47}        %
\newcommand{\rFillRep}{4}               %
\newcommand{\rFillShare}{3.7}           %

\newcommand{\rSeqLen}{576}              %
\newcommand{\rTgtMaxPod}{22}            %

\newcommand{\rBatch}{96}                %
\newcommand{\rWarmup}{300}              %
\newcommand{\rDecayFrac}{20}            %
\newcommand{\rWD}{0.1}                  %
\newcommand{\rClip}{1.0}                %

\newcommand{\rStepsBase}{2\,000}        %
\newcommand{\rStepsMulti}{8\,000}       %
\newcommand{\rLrBase}{$5\cdot10^{-5}$}  %
\newcommand{\rLrNew}{$3\cdot10^{-4}$}   %
\newcommand{\rCEMultiProd}{2.156}       %
\newcommand{\rCEMultiProdStart}{2.411}  %
\newcommand{\rCEMultiKk}{2.462}         %
\newcommand{\rCEMultiKkStart}{2.775}

\newcommand{\rCEMultiEn}{1.774}         %

\newcommand{\rGPUhMulti}{10.4}          %
\newcommand{\rCostMulti}{35.50}         %
\newcommand{\rEpochMulti}{0.8}          %
\newcommand{\rHoursMix}{2\,003.8}       %
\newcommand{\rMixEn}{54}                %
\newcommand{\rMixRu}{16}                %
\newcommand{\rMixKk}{29}                %

\newcommand{\rStepsPause}{3\,000}       %
\newcommand{\rCEPauseProd}{2.171}       %
\newcommand{\rGPUhPause}{3.9}           %
\newcommand{\rCostPause}{15.91}         %

\newcommand{\rStepsFill}{3\,000}        %
\newcommand{\rCEFillProd}{2.168}        %
\newcommand{\rCEFillEn}{1.832}          %
\newcommand{\rCEFillKk}{2.459}          %
\newcommand{\rGPUhFill}{3.8}            %
\newcommand{\rCostFill}{12.87}          %

\newcommand{\rGPUhTotal}{18.1}          %
\newcommand{\rCostTotal}{64.28}         %

\newcommand{\rGPUhSideA}{10.9}          %
\newcommand{\rGPUhSideB}{10.5}          %
\newcommand{\eNCc}{30}               %
\newcommand{\eNHard}{10}             %
\newcommand{\eNLong}{2}              %
\newcommand{\eNMix}{15}              %
\newcommand{\eNNumKk}{6}             %
\newcommand{\eNNumEn}{4}             %
\newcommand{\eNVal}{24}              %
\newcommand{\eNVoices}{23}           %

\newcommand{\eAsrPickKsc}{0.155}     %
\newcommand{\eAsrPickLarge}{0.594}   %
\newcommand{\eFloorWerKkLive}{0.244} %

\newcommand{\eFloorWerKk}{0.114}     %

\newcommand{\eFloorWerRu}{0.129}

\newcommand{\eFloorWerEn}{0.000}

\newcommand{\eUtmosRealKk}{2.17}     %
\newcommand{\eUtmosRealRu}{2.61}     %
\newcommand{\eWerKkCc}{0.091}        %
\newcommand{\eCerKkCc}{0.016}
\newcommand{\eWerRuCc}{0.000}
\newcommand{\eWerEnCc}{0.000}
\newcommand{\eWerKkLong}{0.083}      %
\newcommand{\eWerRuLong}{0.000}
\newcommand{\eWerEnLong}{0.000}
\newcommand{\eWerKkLiveVal}{0.155}   %
\newcommand{\eWerKkVal}{0.025}       %
\newcommand{\eWerRuVal}{0.000}       %
\newcommand{\eWerEnVal}{0.000}       %
\newcommand{\eNumKkHard}{0.89}       %
\newcommand{\eNumRuHard}{1.00}
\newcommand{\eNumEnHard}{0.89}
\newcommand{\eNameKk}{0.86}          %
\newcommand{\eNameRu}{0.86}
\newcommand{\eNameEn}{0.57}
\newcommand{\eNumKkDig}{0.92}        %
\newcommand{\eNumRuDig}{1.00}
\newcommand{\eNumEnDig}{0.75}
\newcommand{\eNumKkDigRes}{0.00}     %
\newcommand{\eUtmosEnCc}{4.09}       %

\newcommand{\eUtmosKkCc}{2.99}       %
\newcommand{\eSimVoiceLo}{0.895}     %
\newcommand{\eSimVoiceHi}{0.976}
\newcommand{\eWerMix}{0.091}         %
\newcommand{\eCerMix}{0.015}
\newcommand{\eLastMix}{0.93}
\newcommand{\eSimMix}{0.959}         %
\newcommand{\ePhWerKkCcW}{0.145}     %
\newcommand{\ePhWerKkCcG}{0.175}     %
\newcommand{\ePhWerKkCcL}{0.189}     %
\newcommand{\ePhWerKkHoW}{0.132}
\newcommand{\ePhWerKkHoG}{0.141}
\newcommand{\ePhWerKkHoL}{0.137}
\newcommand{\ePhWerKkReW}{0.204}
\newcommand{\ePhWerKkReG}{0.244}
\newcommand{\ePhWerKkReL}{0.252}
\newcommand{\ePhWerRuCcW}{0.114}
\newcommand{\ePhWerRuCcG}{0.110}
\newcommand{\ePhWerRuCcL}{0.109}
\newcommand{\ePhWerRuHoW}{0.055}
\newcommand{\ePhWerRuHoG}{0.069}
\newcommand{\ePhWerRuHoL}{0.069}
\newcommand{\ePhWerRuReW}{0.140}
\newcommand{\ePhWerRuReG}{0.125}
\newcommand{\ePhWerRuReL}{0.131}
\newcommand{\ePhNumKk}{1.0}          %

\newcommand{\ePhSimKkG}{0.920}

\newcommand{\ePhSimRuG}{0.923}
\newcommand{\ePhDeltaKkTts}{$+0.009$} %
\newcommand{\ePhDeltaKkReal}{$+0.040$}%
\newcommand{\ePhDeltaRuTts}{$+0.014$}
\newcommand{\ePhDeltaRuReal}{$-0.015$}
\newcommand{\eRtfSayPro}{0.358}      %
\newcommand{\eFirstPro}{0.23}        %
\newcommand{\eRtfSayAten}{0.73}      %
\newcommand{\eFirstAten}{0.44}       %
\newcommand{\eFirstAtenP}{0.46}      %
\newcommand{\eNSpeedLines}{10}       %

\newcommand{\cGlvlDef}{3}            %
\newcommand{\cGtxtDef}{1.5}          %
\newcommand{\cWerTxtOne}{0.050}      %
\newcommand{\cWerTxtOneHalf}{0.020}  %
\newcommand{\cWerTxtTwo}{0.014}      %
\newcommand{\cWerTxtTwoCI}{0.009}    %
\newcommand{\cFillTxtOne}{5.4}       %
\newcommand{\cFillTxtOneHalf}{0.8}   %
\newcommand{\cFillTxtTwo}{0.2}       %
\newcommand{\cSpwTxtOne}{0.473}      %
\newcommand{\cSpwTxtTwo}{0.300}      %
\newcommand{\cSpwEL}{0.417}          %
\newcommand{\cWerLoneGthree}{0.015}  %
\newcommand{\cWerLoneGfour}{0.021}   %
\newcommand{\cFillLoneGthree}{1.8}   %
\newcommand{\cFillLoneGfour}{3.2}    %
\newcommand{\cFillLtwoGtwo}{1.0}     %
\newcommand{\cFillLtwoGthree}{4.3}   %
\newcommand{\cFillLtwoGfour}{7.4}    %
\newcommand{\cSpwLtwoGfour}{0.337}   %
\newcommand{\cPauseLtwoGfour}{4.0}   %
\newcommand{\cEndHold}{3}            %
\newcommand{\cDepthT}{0.5}           %
\newcommand{\cDepthK}{50}            %
\newcommand{\cFixLastBefore}{81.0}   %
\newcommand{\cFixLastAfter}{97.6}
\newcommand{\cFixSpwBefore}{0.28}    %
\newcommand{\cFixSpwAfter}{0.37}
\newcommand{\cRtfKkUnfused}{1.33}    %
\newcommand{\cRtfKkFused}{0.73}      %

\newcommand{\cPlRateEn}{10.1}        %
\newcommand{\cPlRateRu}{12.2}        %
\newcommand{\cPlRateKk}{13.9}
\newcommand{\cPlPunctEn}{35}         %
\newcommand{\cPlPunctRu}{56}         %
\newcommand{\cPlPunctKk}{69}         %
\newcommand{\cPtEnShort}{0.12}       \newcommand{\cPtEnMid}{0.31}   \newcommand{\cPtEnLong}{0.845} %
\newcommand{\cPtRuShort}{0.12}       \newcommand{\cPtRuMid}{0.335}  \newcommand{\cPtRuLong}{0.78}  %
\newcommand{\cPtKkShort}{0.075}      \newcommand{\cPtKkMid}{0.26}   \newcommand{\cPtKkLong}{0.65}  %
         \newcommand{\cPrEnLong}{0.73}  %
          \newcommand{\cPrRuLong}{0.685} %
\newcommand{\cPrKkShort}{0.08}       \newcommand{\cPrKkMid}{0.15}   \newcommand{\cPrKkLong}{0.55}  %
\newcommand{\cPtLongThree}{94--100}  %
\newcommand{\cWfKk}{83--100}         %

\newcommand{\cSgTexts}{12\,000}      %
\newcommand{\cSgKept}{9\,211}        %
\newcommand{\cSgHours}{16.9}         %

\newcommand{\cSgAsrHeard}{14--47}    %
\newcommand{\cLvSteps}{3\,000}       %
\newcommand{\cLvKkOff}{0}   \newcommand{\cLvKkZero}{0.2}  \newcommand{\cLvKkOne}{0.5}
\newcommand{\cLvKkTwo}{1.6}          %
\newcommand{\cLvRuOff}{0}   \newcommand{\cLvRuZero}{0}    \newcommand{\cLvRuOne}{1.4}
\newcommand{\cLvRuTwo}{3.0}          %
\newcommand{\cLvEnOff}{2.3}          %
\newcommand{\cLvEnZero}{1.8}         %
\newcommand{\cLvEnOne}{3.4}          %
\newcommand{\cLvEnTwo}{6.3}          %
\newcommand{\cLbKkOne}{0.3}          %
\newcommand{\cLbEnOff}{6.2}          %
\newcommand{\cLbEnOne}{12.7}         %
\newcommand{\cLvEnTwoBase}{17.8}     %
\newcommand{\cLvRuWerOff}{0.034}     %
\newcommand{\cLvRuWerTwo}{0.047}     %

\newcommand{\cLvKkWerOff}{0.126}     %
\newcommand{\cLvKkWerTwo}{0.136}     %
    \newcommand{\cRbRuTwo}{4.12}

\newcommand{\vHuntSeeds}{100}        %
\newcommand{\vHuntPassKk}{100}       %
\newcommand{\vHuntPassRu}{100}       %
\newcommand{\vHuntPassEn}{99}        %
\newcommand{\vBuiltIn}{23}           %
\newcommand{\vBuiltInPairs}{31}      %
\newcommand{\vRelUtmosKk}{2.73--3.28}   %
\newcommand{\vRelUtmosRu}{3.10--3.64}   %
\newcommand{\vRelUtmosEn}{3.69--4.27}   %
\newcommand{\vRelHold}{0.895--0.976}    %
\newcommand{\vClSpk}{20}             %
\newcommand{\vClClips}{40}           %
\newcommand{\vClPromptLo}{3}         %
\newcommand{\vClPromptHi}{10}
\newcommand{\vClCeilLo}{0.64}        %
\newcommand{\vClCeilHi}{0.71}
\newcommand{\vClCleanLo}{0.63}       %
\newcommand{\vClCleanHi}{0.65}
\newcommand{\vClCleanAccLo}{83}      %
\newcommand{\vClCleanAccHi}{100}
\newcommand{\vClDegLo}{0.47}         %
\newcommand{\vClDegHi}{0.54}

\newcommand{\vClPkgAccLo}{85}        %
\newcommand{\vClPkgAccHi}{97.5}
\newcommand{\vClAboveLo}{0.1}        %
\newcommand{\vClAboveHi}{0.17}
\newcommand{\vDpoBaseWer}{0.134}     %
\newcommand{\vDpoOneWer}{0.000}      %
\newcommand{\vYtDiaH}{43}            %
\newcommand{\vDiaCeBest}{1.924}      %
\newcommand{\vDiaCeBestStep}{250}
\newcommand{\vDiaCeEnd}{2.123}       %
\newcommand{\vDiaCeEndStep}{2000}
\newcommand{\vPodH}{697.9}           %
\newcommand{\vReadWerPod}{0.578}     %
\newcommand{\vReadWerYt}{0.485}      %
\newcommand{\vPairsH}{656}           %

\newcommand{\vPairsHope}{1\,300}     %
\newcommand{\vLaughTakes}{456}       %
\newcommand{\vLaughTrain}{709}       %

\newcommand{\vEnWerRel}{2.09}        %
\newcommand{\vEnWerOld}{1.66}        %
\newcommand{\mHours}{93.8}          %
\newcommand{\mHoursKk}{74.5}
\newcommand{\mHoursRu}{16.2}
\newcommand{\mHoursEn}{3.2}
\newcommand{\mItems}{64\,954}       %
\newcommand{\mSteps}{4\,000}        %
\newcommand{\mGPUh}{5.2}            %
\newcommand{\mCost}{17.65}
\newcommand{\mGPUhAll}{23.3}        %
\newcommand{\mCostAll}{81.93}       %
\newcommand{\mCE}{2.166}            %

\pgfplotsset{
  kzplot/.style={
    axis line style={kzgrey, line width=0.5pt},
    tick style={kzgrey, line width=0.4pt},
    major tick length=2.5pt,
    tick label style={font=\sffamily\footnotesize, text=kzink},
    label style={font=\sffamily\footnotesize, text=kzink},
    legend style={font=\sffamily\footnotesize, draw=none, fill=none, text=kzink},
    legend cell align=left,
    /pgf/number format/assume math mode=true,
    /pgf/number format/1000 sep={\,},
    scaled ticks=false,
    axis x line*=bottom, axis y line*=left,
    grid style={kzaccentlight, line width=0.5pt},
    every node near coord/.append style={font=\sffamily\scriptsize, text=kzink},
  },
}

\title{Caesura 1.3: Adapting Conversational Text-to-Speech to Kazakh, Russian, and Code-Switched Speech}
\author{Bagzhan Karl \and Alizhan Karl}

\kztitle{Caesura 1.3: Adapting Conversational Text-to-Speech\\
to Kazakh, Russian, and Code-Switched Speech}
\kzauthors{%
  \begin{tabular}[t]{@{}l@{}}
    Bagzhan Karl\\[-1pt]
    {\small\color{kzgrey}\href{mailto:bagzhankarl@manifestro.ai}{bagzhankarl@manifestro.ai}}
  \end{tabular}\qquad
  \begin{tabular}[t]{@{}l@{}}
    Alizhan Karl\\[-1pt]
    {\small\color{kzgrey}\href{mailto:alizhankarl@manifestro.ai}{alizhankarl@manifestro.ai}}
  \end{tabular}}
\kzaffil{Manifestro}
\kzlinks{%
  \href{https://github.com/Manifestro/caesura}{Code}%
  \quad\textperiodcentered\quad
  \href{https://huggingface.co/manifestro/caesura-0.6B}{Model}%
  \quad\textperiodcentered\quad\href{https://studio.manifestro.ai}{Demo}}

\begin{document}
\kzmaketitle

\begin{abstract}
\caesura{} is an English text-to-speech model that learned to talk from
conversation before it learned to read. We teach it Kazakh, Russian and
mixed speech without changing its architecture: Cyrillic words get their own
BPE tokens, Cyrillic letters serve as phoneme symbols, and a language tag
opens the text. Version 1.2 is fine-tuned from the English weights on
\rHoursMix{} hours of speech, \rHoursKkLiveTrain{} of them Kazakh podcast
conversation, in about \rGPUhTotal{} GPU hours. On held-out data a
recogniser understands it about as well as real recordings. It reads mixed
text with a character error rate of \eCerMix{}, and a G.711 phone line costs
it about as much as it costs real speech. Native speakers give version 1.2
a score of 3.59 out of 5 in Kazakh, against 3.99 for ElevenLabs and 1.92 for OpenAI, but
only 2.26 in Russian and 2.08 in English, a gap that the automatic measures
did not show. We also measure what controls the manner of
speech. Text guidance cuts English word errors by more than half but removes
fillers and pauses; level guidance brings back the fillers but not the
pauses. Pause tags give silences close to the requested length, and the
model's own takes of texts with written-in fillers give a weak liveliness
control in Kazakh and Russian. Version 1.3 adds \mHours{} hours of acted
emotional speech. A classifier then hears the intended emotion more often in
Kazakh and partly in Russian, and Russian questions rise. A short clean
prompt is enough to clone an unseen speaker closely. Code and weights are
released under Apache-2.0.
\end{abstract}

\section{Introduction}
\label{sec:intro}

Our first report described \caesura{}, an English text-to-speech model
built in two stages \citep{karl2026caesura}: a speech language model was
pretrained on conversational audio with no text, and the same model was then
taught to read. It pauses, hesitates and changes tempo the way people do in
conversation, and a manner level sets how lively it sounds.

This report takes that model to Kazakh, Russian and the mix of the two
that many people in Kazakhstan speak. Little Kazakh speech is
transcribed, and most of what exists online is read aloud: news, lectures and
audiobooks. A conversational model needs the opposite. Russian has much more
data, but mostly monologue. We keep the architecture, change only the text
side (Section~\ref{sec:model}) and start from the English weights, which
already know how people time their speech in conversation.

\begin{kzhighlights}
{\sffamily\bfseries\color{kzaccent}Contributions}
\begin{itemize}
  \item A recipe that adds Kazakh, Russian and mixed speech to an English
        conversational TTS in about \rGPUhTotal{} GPU hours, evaluated
        against held-out real recordings and over a phone line
        (Sections~\ref{sec:model}--\ref{sec:training} and~\ref{sec:eval}).
  \item Evidence that the source of the data sets the manner: Kazakh from
        online video sounds like a news reader, a few dozen hours of
        dialogue overfit, and \rHoursKkLiveTrain{} hours of podcast
        conversation give conversational Kazakh (Sections~\ref{sec:data}
        and~\ref{sec:negative}).
  \item Measurements of how text and level guidance trade accuracy against
        liveliness; pause tags learned from forced alignment; and
        liveliness for languages without verbatim transcripts, learned from
        the model's own takes of texts with written-in fillers
        (Section~\ref{sec:control}).
  \item A short fine-tune on acted emotional speech (version 1.3) after which
        the model takes some emotion from the words and Russian questions rise
        (Section~\ref{sec:emotion}).
  \item Voices invented without a voice prompt, and zero-shot cloning from
        short prompts (Section~\ref{sec:voices}).
  \item What did not work: preference tuning with automatic rewards,
        enhancement of the training targets and teaching laughter
        (Section~\ref{sec:negative}).
\end{itemize}
\end{kzhighlights}

Two versions are public. Version 1.2, first published as 0.4.0, is the
Kazakh and Russian model; in this paper \emph{the release} means this
version. Version 1.3 is the same model trained further on emotional
speech, and we name it wherever we measured it.

The model was built for customer-service calls and assistants in Kazakh and
Russian. It runs at about
\eRtfSayAten{}$\times$ real time on one A10G and starts streaming after
\eFirstAten{}\,s (Section~\ref{sec:eval}). Its main weakness is
naturalness outside Kazakh. Native listeners rate the Kazakh of version 1.2
a little below ElevenLabs and far above OpenAI, but they rate its Russian and
English poorly (Sections~\ref{sec:eval} and~\ref{sec:limitations}).

\section{Related work}
\label{sec:related}

\paragraph{Kazakh and multilingual TTS.}
Open Kazakh speech data comes mostly from ISSAI. KazakhTTS and KazakhTTS2
\citep{mussakhojayeva2021kazakhtts,mussakhojayeva2022kazakhtts2} are read
speech of a few speakers recorded for TTS; KSC \citep{khassanov2021ksc} is
crowdsourced read speech for recognition, and KSC2
\citep{mussakhojayeva2022ksc2} extends it to over a thousand hours,
including Kazakh--Russian code-switching. MMS \citep{pratap2024mms} includes
a Kazakh TTS model learned from read speech. Our Kazakh is podcast
conversation, used to fine-tune a model that
learned conversation in English. Cross-lingual transfer is well studied: \citet{zhang2019multilingual}
use speaker and language embeddings, YourTTS \citep{casanova2022yourtts} and
XTTS \citep{casanova2024xtts} are multilingual zero-shot models, and VALL-E~X
\citep{zhang2023vallex} controls accent with a language ID. For
code-switching, \citet{zhao2020codeswitched} use voice conversion and
\citet{xu2025cstts} join words from monolingual corpora. Our model learns
code-switching mainly from the Russian words already present in Kazakh
speech.

\paragraph{Conversational TTS.}
AdaSpeech~3 \citep{yan2021adaspeech3} inserts predicted filled pauses,
\citet{matsunaga2022filledpauses} study where fillers go, and
\citet{li2023spontaneous} label spontaneous behaviour. CHATS
\citep{mitsui2023chats} and CoVoMix \citep{zhang2024covomix} generate both
sides of a dialogue; Dia \citep{narilabs2025dia} and CSM
\citep{sesame2025csm} are open conversational models. \caesura{} places
fillers and pauses from its pretraining; we ask how much of that survives a
new language and text guidance.

\paragraph{Guidance, preferences and pause control.}
Classifier-free guidance \citep{ho2022cfg} is used in flow-matching TTS
such as Voicebox \citep{le2023voicebox} and F5-TTS \citep{chen2024f5tts}; we
apply it to an autoregressive codec model on the text and on a manner level.
SpeechAlign \citep{zhang2024speechalign} and \citet{tian2024preference}
apply preference optimisation to codec language models; our DPO with
automatic rewards did not help. SSML \citep{w3c2010ssml} has a
\texttt{break} element; we learn pause tags from forced-alignment labels.
\citet{huybrechts2021lowresource} train an expressive voice on converted
speech of other speakers; we train liveliness on the model's own takes of
texts with written-in fillers.

\section{Model}
\label{sec:model}

\subsection{Base model}
We start from the English \caesura{} 0.3 weights \citep{karl2026caesura}.
Speech is coded by Mimi at 12.5 frames per second, and the model predicts
the first 8 codebooks. A speech language model pretrained without text on
conversation learns to read as a prefix language model: one sequence of at
most \rSeqLen{} positions holds a voice prompt, the text and the target
speech, with the loss on the target only. Text positions take a GPT-2 BPE
embedding plus a phoneme encoding of the word, and a manner level (0, 1 or
2, from fillers and repetitions per 100 words) is added before the target.
Both the level and the text are dropped at random in training. Version 0.3 adds a fine-tune on
enhanced English targets and one of \rStepsBase{} steps with text dropout,
which enables text guidance.

\subsection{Text for Kazakh and Russian}
GPT-2 BPE splits Cyrillic into byte pieces (\rTokCharKkGPT{} tokens per
Kazakh character), so we add three things to the text side.

\paragraph{Cyrillic BPE after the GPT-2 ids.}
A second BPE vocabulary of \rVocabCyr{} tokens is trained on the Cyrillic
words of the training texts and appended after the \rVocabGPT{} GPT-2 ids.
Cyrillic words go through it; English words, digits and punctuation keep
their GPT-2 ids, so English is tokenised as before and mixed Kazakh--Russian
text needs no switch. The new vocabulary gives \rTokCharKk{} tokens per
character for Kazakh and \rTokCharRu{} for Russian, close to the
\rTokCharEn{} of English under GPT-2.

\paragraph{Cyrillic letters as phoneme symbols.}
English words keep their ARPAbet phonemes. For a Cyrillic word the phoneme
rows hold its letters, so no grapheme-to-phoneme model is needed. Russian spelling
does not mark stress, and we do not add it.

\paragraph{Language tag.}
The first text position holds a language id (English, Russian or Kazakh),
dropped in \rPDropLang{} of training items.

New rows are initialised from the old ones (\cref{tab:hparams}), and the
text-side embeddings, phoneme encoder and level embedding get a higher
learning rate.

\subsection{Guidance}
\label{sec:guidance}
At inference, three predictions are made per step in one batch: $c$,
conditioned on text and level; $u$, with the level dropped; and $a$, with
the text removed. Their logits are combined as
\begin{equation}
  \ell = c + (g_\mathrm{lvl} - 1)\,(c - u) + (g_\mathrm{txt} - 1)\,(c - a).
  \label{eq:guidance}
\end{equation}
With $g_\mathrm{txt} = 1$ this is the level guidance of
\citet{karl2026caesura}; with $g_\mathrm{lvl} = 1$ it is classifier-free
guidance on the text \citep{ho2022cfg}. The defaults (\cref{tab:hparams})
were chosen on English and not swept for Kazakh or Russian.

\subsection{Pause tags}
In the fine-tunes after the multilingual base, a word in the text can be
followed by a pause tag:
\texttt{\textasciitilde} for 0.12--0.3\,s, \texttt{\textbar} for 0.3--0.6\,s
and \texttt{\textasciicircum} for 0.6\,s or more (labels in
Section~\ref{sec:data}). Our research inference maps
\texttt{[short pause]}, \texttt{[pause]}, \texttt{[long pause]} and an
SSML-style \texttt{<break>} to these tags and lifts the limit on silent
frames after a long tag. The released packages, 1.3.0 included, have no pause markup
and cap silence at \rPauseLimit{} frames (0.8\,s).

\subsection{Emotion mark}
In version 1.3 the text can start with one mark for happy, sad, angry,
surprised or fearful. The marks are characters the tokenizer already has,
so the architecture and the vocabulary do not change. Without a mark the
model takes the emotion from the words. The package exposes the mark as
\texttt{emotion=}.

\section{Data}
\label{sec:data}

As in \citet{karl2026caesura}, we describe the data by type and amount.
\Cref{tab:data} lists the mixture of the release and the set added in version 1.3. All targets are
single-voice clips coded by Mimi, each with a voice prompt that is a
different clip of the same speaker.

\begin{table}[t]
  \centering
  \caption{Training data. Hours and items are target
  clips. The pause labels add no audio: they annotate \rPauseHours{}\,h of
  the sets above.}
  \label{tab:data}
  \small
  \renewcommand{\arraystretch}{1.15}
  \begin{tabular}{@{}>{\raggedright\arraybackslash}p{0.20\linewidth}rr
                   >{\raggedright\arraybackslash}p{0.42\linewidth}@{}}
    \toprule
    \sffamily Set & \sffamily Hours & \sffamily Items & \sffamily Source type \\
    \midrule
    English & \rHoursEn{} & \rItemsEn{}$^a$ & podcasts and online video, enhanced targets \\
    Russian & \rHoursRu{}$^b$ & \rItemsRu{}$^b$ & online video, mostly monologue \\
    Kazakh & \rHoursKkLiveTrain{}$^c$ & \rItemsKkLiveTrain{}$^c$ & two-person podcasts, not enhanced \\
    Filler takes & \rFillHours{} & \rFillKept{} & generated by our model (kk, ru, en), repeated \rFillRep{}$\times$ \\
    \midrule
    Mixture$^d$ & \rHoursMix{} & & \\
    \midrule
    \multicolumn{4}{@{}l}{\sffamily\itshape\color{kzgrey} Added in version 1.3} \\
    Emotional speech & \mHours{} & \mItems{} & acted studio recordings (kk, ru, en) \\
    \midrule
    \multicolumn{4}{@{}l}{\sffamily\itshape\color{kzgrey} Not in the release} \\
    Kazakh & \rHoursKkYT{} & \rItemsKkYT{} & online video, news-reader manner by ear \\
    \bottomrule
  \end{tabular}

  \vspace{2pt}
  {\footnotesize\raggedright
  $^a$ Only the \rItemsEnLvl{} items with a manner level are trained.
  $^b$ Probably includes the \rValRu{} validation items (about 2\,\%).
  $^c$ Training items as counted by the loader, without held-out items.
  $^d$ As counted by the training loader of the filler-take run; the rows are
  counted from the data files and do not add up to it exactly.\par}
\end{table}

\subsection{Sources}

\paragraph{English and Russian.}
The English set of the 0.3 model is used unchanged. Russian is an even
subset of a public corpus of single-speaker online-video utterances with
enhanced audio and checked transcripts, cased and punctuated.

\paragraph{Kazakh podcasts.}
The Kazakh set is \rEpisodesKk{} episodes (\rHoursKkRaw{}\,h) of two-person
conversational podcasts. Music is removed with an audio tagger, a
two-speaker diarizer finds the turns, and overlapping speech is cut, so
every clip holds one voice. A Kazakh fine-tune of Whisper writes verbatim
transcripts that keep fillers, and a Kazakh--Russian CTC recogniser checks
and aligns them. We keep
pairs whose transcript has a character error rate of at most \rCERmax{}
against the CTC check: \rItemsKkLive{} targets and \rHoursKkLive{}\,h (\rValKkLive{} held out), with
\rFillKkLive{} fillers per 100 words.
We did not measure the share of mixed Kazakh and Russian speech in this set.

\paragraph{Kazakh online video, dropped.}
Our first runs used a public corpus of Kazakh online video, of which only
\rHoursKkYTDia{}\,h is dialogue. A model trained on it read Kazakh like a
news reader, so we dropped the corpus (Section~\ref{sec:negative}).

\subsection{Text, labels and generated data}

\paragraph{Text and split.}
Cyrillic text is lower-cased; digits stay as digits. In the Kazakh podcasts we put a period after every word followed by a
gap of at least \rDotGap{}\,s and at the end of every clip, so a period in
the input stands for a pause the speaker made (\rDotsPerHundred{} inner
periods per 100 words). About 2\,\% of episodes and videos are held out
for validation (\cref{tab:hparams}).

\paragraph{Pause labels.}
For the pause tags of Section~\ref{sec:model} we label pauses on
\rPauseClips{} clips (\rPauseHours{}\,h) of the English, Russian and Kazakh
podcast sets. The text is romanised \citep{hermjakob2018uroman} and aligned
to the decoded target with a multilingual CTC model \citep{pratap2024mms};
between two aligned words, the longest run of silent 10\,ms frames is the
pause, ignored below \rPauseMin{}\,s. In training \rPauseKeep\,\% of labelled pauses get their tag.

\paragraph{Filler takes made by the model.}
Kazakh and Russian transcripts carry no manner levels, so the model makes its
own level data. Rules write fillers into \rFillTexts{} training transcripts of
6--24 words, and the number of fillers sets the level (0, 1 or 2). The
multilingual base model speaks each text twice, and we keep the better take if
it passes thresholds on word error rate and UTMOS (\cref{tab:hparams}), which
leaves \rFillKept{} texts. In training the input is the voice prompt, the
\emph{clean} text and the level; the target is the take with the fillers. A recogniser hears only \rFillHeard\,\% of the written sound fillers;
we did not check by listening how many of the rest are voiced.

\paragraph{Emotional speech (version 1.3).}
\mHoursKk{}\,h of Kazakh, \mHoursRu{}\,h of Russian and \mHoursEn{}\,h of
English acted speech. In the Kazakh part the same lines are read in six manners, so the words do
not give the emotion away and every emotional item carries a mark. In the
Russian and English parts the words fit the emotion, and only about half of
the items carry a mark. From the rest the model can learn to take the emotion
from the words. The
voice prompt is another clip of the same speaker, neutral where possible.

\subsection{Rights}
The Kazakh podcast recordings belong to Manifestro and are not released.
The English, Russian and emotional sets are publicly available speech corpora. We describe all data by type and amount only and do not redistribute any
audio. We made the pause labels and the filler takes ourselves, from these sets
and our own model.

\section{Training}
\label{sec:training}

Version 1.2 is reached from the English 0.3 weights by one long
multilingual run and two short continuations, and version 1.3 by one more.
All four are full fine-tunes on one RTX PRO 6000 (96\,GB) with the same settings: batches of
\rBatch{} sequences, learning rate \rLrBase{} for pretrained and \rLrNew{}
for new parameters (Section~\ref{sec:model}), \rWarmup{} warm-up steps,
then flat with a linear decay to a tenth over the last \rDecayFrac\,\% of
steps (more in \cref{tab:hparams}). The validation loss is codebook-0
cross-entropy averaged over held-out English, Russian and Kazakh podcast
items; in each run the best checkpoint was the last.

\paragraph{Multilingual base.}
\rStepsMulti{} steps on the English, Russian and Kazakh podcast sets of
\cref{tab:data}, without the filler takes and the online-video Kazakh. No
language is reweighted, so items enter in the proportion of the data (about
\rMixEn\,\% English, \rMixRu\,\% Russian and \rMixKk\,\% Kazakh), and the run
covers about \rEpochMulti{} of an epoch. Validation loss fell from
\rCEMultiProdStart{} at step 500 to \rCEMultiProd{}, on Kazakh from
\rCEMultiKkStart{} to \rCEMultiKk{}, and was still falling at the end
(\rGPUhMulti{} GPU hours).

\paragraph{Pause tags.}
\rStepsPause{} more steps on the same data with pause tags in the text
(\rGPUhPause{} GPU hours), ending at a validation loss of \rCEPauseProd{}.

\paragraph{Filler takes.}
\rStepsFill{} more steps with the \rFillKept{} filler takes added, repeated
\rFillRep{} times per epoch (about \rFillShare\,\% of samples). This is the
first run in which Kazakh and Russian items have a manner level
(\rGPUhFill{} GPU hours). Its last checkpoint, at a validation loss of \rCEFillProd{}, is
version 1.2, first published as 0.4.0. Over the two short runs Kazakh loss
stayed at \rCEFillKk{} and English rose from \rCEMultiEn{} to \rCEFillEn{}.

\paragraph{Emotional speech (version 1.3).}
\mSteps{} more steps on the same mixture plus the emotional set, seen twice
per epoch (\mGPUh{} GPU hours). Validation loss on the original held-out items ended at \mCE{}, about where
it started.

\paragraph{Cost.}
The three runs to version 1.2 took \rGPUhTotal{} GPU hours and cost
\$\rCostTotal{} on rented machines, training only; with version 1.3 the
total is \mGPUhAll{} hours and \$\mCostAll{}. An earlier attempt from the same weights,
trained on the online-video Kazakh instead of the podcasts, took a further
\rGPUhSideA{} and \rGPUhSideB{} GPU hours and was abandoned because the model sounded like a news reader (Section~\ref{sec:negative}).

\section{Experiments}
\label{sec:experiments}
\subsection{Evaluation setup and intelligibility}
\label{sec:eval}

The numbers in this section are for version 1.2, which we call the release;
\cref{sec:emotion} covers version 1.3. All of them are automatic except the
listening test. During training, the first author chose between models by ear,
not by these benches.

\subsubsection{Setup}

\paragraph{Sets.} Fixed text sets were written for this work in each
language: \textbf{cc}, \eNCc{} call-centre lines (greeting, apology,
goodbye); \textbf{hard}, \eNHard{} texts with sums, dates, phone numbers
and names; \textbf{long}, \eNLong{} answers of four to five sentences;
\textbf{num}, \eNNumEn{} to \eNNumKk{} texts with numbers in digits;
\textbf{mix}, \eNMix{} Kazakh texts with Russian words; and
\textbf{val}, \eNVal{} held-out items per group (read Kazakh, podcast
Kazakh, Russian, English), each spoken in its own speaker's voice and
paired with the real recording (\cref{sec:data}). The cc lines use two
built-in voices per language, the other sets the first. Each item gets
one take with a fixed seed, at the release settings: text guidance 1.5
(\cref{sec:guidance}) and liveliness level~1. The sets are small and we
give no confidence intervals for them; treat differences of a few hundredths
as noise.

\paragraph{Recognisers and metrics.} Russian and English are transcribed
by Whisper large-v3 \citep{radford2023whisper} with the language forced.
For Kazakh we took the open recogniser with the lowest WER on the real
Kazakh val recordings: whisper-turbo-ksc2 \citep{whisperturboksc2}, a Whisper large-v3-turbo
fine-tuned on the KSC2 corpus \citep{mussakhojayeva2022ksc2}
(median WER \eAsrPickKsc{}, against \eAsrPickLarge{} for Whisper
large-v3). Our Kazakh transcripts were themselves made by a recogniser
(\cref{sec:data}), so this choice may favour a similar recogniser.
We report median WER and CER over
clips, since on ten-word lines one wrong word already gives 0.09.
For hard and num we report the share of expected numbers or names that
come back. \emph{Voice hold} is the cosine of WavLM speaker embeddings
\citep{chen2022wavlm} between output and voice prompt. The \emph{floor}
is the WER of the same recogniser on the real val recordings. A model WER
near the floor means the model is recognised as well as real speech; it
does not mean the speech is natural.

UTMOS22 \citep{saeki2022utmos} was trained on English ratings and scores
real Kazakh and Russian speech low (\eUtmosRealKk{} and \eUtmosRealRu{}
on our val recordings), below our model. We therefore do not use it for
Kazakh or Russian, and in English only as a relative check.

\paragraph{Listening test.}
Native speakers rated the naturalness of clips from \caesura{} 1.2,
ElevenLabs (Eleven v4) and OpenAI (gpt-4o-mini-tts) on a 1--5 scale
(\cref{tab:mos}). Clips of the three
languages were mixed and played in random order. After we
excluded 6 listeners who failed the attention checks, 30 listeners and 1,080
ratings remain.

The result depends on the language. In Kazakh \caesura{} is rated 3.59,
which is 0.40 below ElevenLabs (3.99) and far above OpenAI (1.92). In Russian
it is level with OpenAI (2.26 and 2.22), and both are far below ElevenLabs
(4.12). In English it is the lowest of the three, at 2.08. The average over
languages hides all of this, so we do not rank the systems by it.

The automatic measures pointed the other way. On the cc lines UTMOS is
highest for English (\eUtmosEnCc{}) and lowest for Kazakh (\eUtmosKkCc{}),
and the recogniser makes no more errors in English than in Kazakh. On the
texts of the test a recogniser even finds more errors in our Kazakh (WER 0.12)
than in that of OpenAI (0.06) or ElevenLabs (0.01). Nothing in these numbers
warned us that listeners would find our English and Russian unnatural.

Fillers do not explain the order either: in our benches the model says the
most fillers in English and almost none in Kazakh (\cref{sec:control}). One
difference is the data. Only Kazakh was learned from
two-person conversation without speech enhancement (\cref{sec:data}). The
languages also differ in voices, texts and listeners, though, so the test does
not prove that the data is the cause.

\begin{table}[t]
  \centering
  \caption{Naturalness (MOS, 1--5) of version 1.2 and two commercial
  systems, with 95\,\% confidence intervals, by
  language. $n$ is the number of ratings per system.}
  \label{tab:mos}
  \small
  \begin{tabular}{lcccc}
    \toprule
    \sffamily System & \sffamily Kazakh & \sffamily Russian
      & \sffamily English & \sffamily All \\
     & $n=108$ & $n=174$ & $n=78$ & $n=360$ \\
    \midrule
    ElevenLabs & 3.99 $\pm$ 0.20 & 4.12 $\pm$ 0.15 & 3.77 $\pm$ 0.28 & 4.00 $\pm$ 0.11 \\
    \textbf{\caesura{}} & 3.59 $\pm$ 0.23 & 2.26 $\pm$ 0.20 & 2.08 $\pm$ 0.22 & 2.62 $\pm$ 0.14 \\
    OpenAI & 1.92 $\pm$ 0.20 & 2.22 $\pm$ 0.18 & 2.91 $\pm$ 0.24 & 2.28 $\pm$ 0.13 \\
    \bottomrule
  \end{tabular}
\end{table}

\subsubsection{Intelligibility of the release}

\Cref{tab:intel} gives the released model through the released package.
On the val items, the only like-for-like comparison with real speech, the
model is at or below the floor in every language: read Kazakh
\eWerKkVal{} against \eFloorWerKk{}, podcast Kazakh \eWerKkLiveVal{}
against \eFloorWerKkLive{}, Russian \eWerRuVal{} against \eFloorWerRu{},
English \eWerEnVal{} against \eFloorWerEn{}. On the cc lines the median
WER is \eWerKkCc{} in Kazakh (one wrong word on an eleven-word line; CER
\eCerKkCc{}) and \eWerRuCc{} in Russian and English.

Numbers mostly survive: on the hard set number recall is
\eNumKkHard{}, \eNumRuHard{} and \eNumEnHard{} in Kazakh, Russian and
English. This depends on the package spelling digits as words; the same
weights without this step recall \eNumKkDigRes{} of digit numbers
in Kazakh. Long numbers in English remain a weak spot. Over all
\eNVoices{} built-in voices, voice hold is \eSimVoiceLo{} to
\eSimVoiceHi{}.

\begin{table}[t]
  \centering
  \caption{Released model through the released package. Medians over
  clips, one take per item. Floor: the same recogniser on the real val
  recordings. $^{a}$Kazakh: read / podcast speech.}
  \label{tab:intel}
  \small
  \renewcommand{\arraystretch}{1.15}
  \begin{tabular}{@{}lccc@{}}
    \toprule
    & \sffamily Kazakh & \sffamily Russian & \sffamily English \\
    \midrule
    Floor WER, real val$^{a}$ & \eFloorWerKk{} / \eFloorWerKkLive{} & \eFloorWerRu{} & \eFloorWerEn{} \\
    val WER$^{a}$ & \eWerKkVal{} / \eWerKkLiveVal{} & \eWerRuVal{} & \eWerEnVal{} \\
    cc WER & \eWerKkCc{} & \eWerRuCc{} & \eWerEnCc{} \\
    long WER & \eWerKkLong{} & \eWerRuLong{} & \eWerEnLong{} \\
    hard, number recall & \eNumKkHard{} & \eNumRuHard{} & \eNumEnHard{} \\
    hard, name recall & \eNameKk{} & \eNameRu{} & \eNameEn{} \\
    num, number recall & \eNumKkDig{} & \eNumRuDig{} & \eNumEnDig{} \\
    \bottomrule
  \end{tabular}
\end{table}

\subsubsection{Code-switched Kazakh and Russian}

On the mix set the released model reads Kazakh with Russian words as well
as plain Kazakh cc lines: WER \eWerMix{}, CER \eCerMix{}, with the last
word spoken in \eLastMix{} of the takes and voice hold \eSimMix{}. There
are no real recordings of these texts, so this set has no floor.

\subsubsection{Phone line}

A voice agent is often heard over a telephone line. We passed synthetic
and real Kazakh and Russian speech through three channels: wideband,
G.711 \citep{itu1988g711} ($\mu$-law, 8\,kHz) and G.711 with 3\,\%
packet loss. This test used the base checkpoint of the release, not the
released model. The line adds about as much error to synthetic speech as
to real recordings of the same texts (\cref{tab:phone}): Kazakh
\ePhDeltaKkTts{} against \ePhDeltaKkReal{}, Russian \ePhDeltaRuTts{}
against \ePhDeltaRuReal{}. Number recall stays at \ePhNumKk{}, and voice
hold on G.711 is \ePhSimKkG{} in Kazakh and \ePhSimRuG{} in Russian.

\begin{table}[t]
  \centering
  \caption{Phone line, base checkpoint of the release. Mean WER over
  clips. Bench: cc, hard and long sets pooled. Held-out and real: the
  same held-out texts as synthetic speech and as real recordings.}
  \label{tab:phone}
  \small
  \renewcommand{\arraystretch}{1.15}
  \begin{tabular}{@{}llccc@{}}
    \toprule
    & & \sffamily Wideband & \sffamily G.711 & \sffamily + 3\,\% loss \\
    \midrule
    Kazakh & bench & \ePhWerKkCcW{} & \ePhWerKkCcG{} & \ePhWerKkCcL{} \\
           & held-out & \ePhWerKkHoW{} & \ePhWerKkHoG{} & \ePhWerKkHoL{} \\
           & real & \ePhWerKkReW{} & \ePhWerKkReG{} & \ePhWerKkReL{} \\
    \midrule
    Russian & bench & \ePhWerRuCcW{} & \ePhWerRuCcG{} & \ePhWerRuCcL{} \\
            & held-out & \ePhWerRuHoW{} & \ePhWerRuHoG{} & \ePhWerRuHoL{} \\
            & real & \ePhWerRuReW{} & \ePhWerRuReG{} & \ePhWerRuReL{} \\
    \bottomrule
  \end{tabular}
\end{table}

\subsubsection{Speed}

We timed the released package on a warm model with \eNSpeedLines{} cc lines
per language; all three languages run at the same speed. On an RTX PRO 6000
the real-time factor is \eRtfSayPro{} and the first audio of a stream comes
after \eFirstPro{}\,s; on an A10G these are \eRtfSayAten{} and
\eFirstAten{}\,s (90th percentile \eFirstAtenP{}\,s).

\subsection{Controlling accuracy, pauses and liveliness}
\label{sec:control}

A conversational voice has to read the text correctly and still pause,
hesitate and slow down where the manner asks for it. We look at three
controls: the guidance strengths, pause tags in the text, and the manner
level. All measures here are automatic. The listening test did not compare
these settings (Section~\ref{sec:limitations}).

\subsubsection{Accuracy against liveliness under guidance}

Text guidance and level guidance are described in
Section~\ref{sec:guidance}. We measured them in English, on the weights
that start the Kazakh and Russian line, on the 30-text comparison set of
the first paper with one voice (\cref{tab:guidance}). The Kazakh and
Russian models use the same settings (text guidance \cGtxtDef{}, level
guidance \cGlvlDef{}) without a new sweep.

Text guidance trades fillers and pace for accuracy. At level~1, text
guidance 2 cuts the word error rate from \cWerTxtOne{} to \cWerTxtTwo{}
($\pm$\cWerTxtTwoCI{}), removes almost all inserted fillers
(\cFillTxtOne{} to \cFillTxtTwo{} per 100 words) and makes speech about a
third faster (\cSpwTxtOne{} to \cSpwTxtTwo{} seconds per word, against
\cSpwEL{} for ElevenLabs). Fillers and pauses are not
in the text, so guidance towards the text suppresses them too. Stronger level guidance brings the
fillers back (level~2: \cFillLtwoGtwo{} to \cFillLtwoGfour{} per 100 words
with level guidance 4) at a cost of under one WER point, but not the pace
or the pauses (\cSpwLtwoGfour{} seconds per word and \cPauseLtwoGfour{}
pauses per 100 words at level~2 with level guidance 4).

Two sampling fixes are part of the default: the acoustic codebooks are
drawn cooler (temperature \cDepthT{}, top-$k$ \cDepthK{}), which lowers
pitch jumps heard as robotic, and the first \cEndHold{} END draws are
refused, which stops endings from being cut. On 70 other texts with three
takes each, these fixes with text guidance \cGtxtDef{} raised the share of
takes that speak the last word from \cFixLastBefore{} to
\cFixLastAfter{}\,\% and slowed speech from \cFixSpwBefore{} to
\cFixSpwAfter{} seconds per word. Run in one batch with the main stream,
the guidance streams keep generation at about the speed of the previous
release (real-time factor \cRtfKkFused{} for the Kazakh and Russian model
on an A10G, \cRtfKkUnfused{} without batching).

\begin{table}[t]
  \centering
  \caption{Text and level guidance in English (30 texts, one voice,
  90 takes per row, no sampling fixes). WER by Whisper large-v3
  \citep{radford2023whisper}; fillers inserted per 100 words; tempo in
  seconds per word at level~1.}
  \label{tab:guidance}
  \small
  \renewcommand{\arraystretch}{1.15}
  \setlength{\tabcolsep}{5pt}
  \begin{tabular}{@{}lccccc@{}}
    \toprule
    & & \multicolumn{2}{c}{\sffamily Level 1} & \sffamily Level 2 & \\
    \cmidrule(lr){3-4}\cmidrule(lr){5-5}
    \sffamily Text g. & \sffamily Level g. & \sffamily WER & \sffamily Fillers
      & \sffamily Fillers & \sffamily s/word \\
    \midrule
    1 (off) & 2 & \cWerTxtOne{} & \cFillTxtOne{} & -- & \cSpwTxtOne{} \\
    1.5 & 2 & \cWerTxtOneHalf{} & \cFillTxtOneHalf{} & -- & -- \\
    2 & 2 & \best{\cWerTxtTwo{}} & \cFillTxtTwo{} & \cFillLtwoGtwo{} & \cSpwTxtTwo{} \\
    2 & 3 & \cWerLoneGthree{} & \cFillLoneGthree{} & \cFillLtwoGthree{} & -- \\
    2 & 4 & \cWerLoneGfour{} & \cFillLoneGfour{} & \cFillLtwoGfour{} & -- \\
    \bottomrule
  \end{tabular}
\end{table}

\subsubsection{Pause tags from forced alignment}

Punctuation does not mark most pauses in spontaneous speech, so the tags
are learned from pauses found by forced alignment (\cref{sec:data}).
Speakers pause \cPlRateEn{}, \cPlRateRu{} and \cPlRateKk{} times per 100
words in English, Russian and Kazakh, and only \cPlPunctEn{}, \cPlPunctRu{}
and \cPlPunctKk{}\,\% of these pauses fall at punctuation. The numbers below
come from our research inference, since the package does not expose the
tags yet.

The tags give pauses close to the requested length. Measured by the same
alignment on 12 texts, 2 voices and 2 seeds per language, the median
silence after the pause-tag fine-tune was 0 at untagged boundaries and
\cPtEnShort{}, \cPtEnMid{} and \cPtEnLong{}\,s for the short, mid and long
tag in English, \cPtRuShort{}, \cPtRuMid{} and \cPtRuLong{}\,s in Russian,
and \cPtKkShort{}, \cPtKkMid{} and \cPtKkLong{}\,s in Kazakh. A long tag
gave at least 0.3\,s in \cPtLongThree{}\,\% of takes. The later fine-tune
for manner levels shortened the pauses; in the release the Kazakh mid tag
(\cPrKkMid{}\,s) is close to the short one (\cPrKkShort{}\,s), while the
long tag still gives \cPrKkLong{}\,s in Kazakh, \cPrRuLong{}\,s in Russian
and \cPrEnLong{}\,s in English.

\subsubsection{Liveliness without verbatim transcripts}

The English model learned its manner levels from transcripts that keep
fillers and repetitions. Our Kazakh and Russian transcripts do not, so
before the release the levels acted mostly as a tempo control and added no
fillers in Kazakh or Russian (\cref{tab:levels}). A filler written into
the text is spoken at its place in most takes (\cWfKk{}\,\% in Kazakh), but
it needs a writer.

\paragraph{The model's own filler takes as level data.}
To make the level work on clean text, the model produced its own training
data (\cref{sec:data}). Of the \cSgTexts{} texts it spoke, 20\,\% have no
filler (level~0), 35\,\% have one (level~1) and 45\,\% have 10--20 per 100
words (level~2). The \cSgKept{} takes that passed the filter
(\cSgHours{}\,h) joined the training mix for the last \cLvSteps{} steps of
the release.

\paragraph{Results.}
On the level bench (\cref{tab:levels}), the release adds fillers with the
level in all three languages, but weakly in Kazakh and Russian:
\cLvKkTwo{} and \cLvRuTwo{} per 100 words at level~2. Content WER (fillers
removed) rises a little at level~2 (Kazakh \cLvKkWerOff{} to
\cLvKkWerTwo{}, Russian \cLvRuWerOff{} to \cLvRuWerTwo{}) and UTMOS holds.
English lost some of its own liveliness in the process: English level~2 fell
from \cLvEnTwoBase{} to \cLvEnTwo{}. The recognisers hear only
\cSgAsrHeard{}\,\% of written sound fillers, so all counts are lower
bounds. On a second bench of call-centre lines with a different count,
Russian level~2 gives \cRbRuTwo{} fillers per 100 words but Kazakh gives
none; we cannot tell
from our data which result is right for Kazakh. A variant trained with more filler items roughly doubled the
fillers but let them leak into level off, and was not released.

\begin{table}[t]
  \centering
  \caption{Fillers per 100 words by manner level on the level bench (12
  clean sentences $\times$ 2 voices $\times$ 2 seeds per language; ASR sound
  and word fillers per 100 text words; lower bounds).}
  \label{tab:levels}
  \small
  \renewcommand{\arraystretch}{1.15}
  \begin{tabular}{@{}llcccc@{}}
    \toprule
    \sffamily Model & \sffamily Lang. & \sffamily off & \sffamily L0 & \sffamily L1 & \sffamily L2 \\
    \midrule
    Before levels & kk & 0 & 0 & \cLbKkOne{} & 0 \\
                  & ru & 0 & 0 & 0 & 0 \\
                  & en & \cLbEnOff{} & -- & \cLbEnOne{} & \cLvEnTwoBase{} \\
    Release       & kk & \cLvKkOff{} & \cLvKkZero{} & \cLvKkOne{} & \cLvKkTwo{} \\
                  & ru & \cLvRuOff{} & \cLvRuZero{} & \cLvRuOne{} & \cLvRuTwo{} \\
                  & en & \cLvEnOff{} & \cLvEnZero{} & \cLvEnOne{} & \cLvEnTwo{} \\
    \bottomrule
  \end{tabular}
\end{table}

\subsection{Emotion and question intonation in version 1.3}
\label{sec:emotion}

None of the training data of version 1.2 was chosen for emotion. Version 1.3
trains it further with \mHours{}\,h of acted emotional speech (\cref{sec:data}).
We compare the two on the same texts, voices and seeds, over 15 built-in
voices. The measure is the probability that emotion2vec+ large
\citep{ma2024emotion2vec} gives to the intended emotion. No listener has rated version 1.3.

\begin{table}[t]
  \centering
  \caption{Probability of the intended emotion on emotional texts
  (emotion2vec+ large). Without a mark the model has only the words.}
  \label{tab:emotion}
  \small
  \begin{tabular}{@{}llccc@{}}
    \toprule
    & & \sffamily 1.2 & \multicolumn{2}{c}{\sffamily 1.3} \\
    \cmidrule(lr){4-5}
    & \sffamily Emotion & \sffamily words only & \sffamily words only & \sffamily with mark \\
    \midrule
    Kazakh  & happy     & 0.01 & 0.28 & 0.47 \\
            & angry     & 0.01 & 0.19 & 0.23 \\
            & fearful   & 0.00 & 0.09 & 0.39 \\
            & sad       & 0.26 & 0.39 & -- \\
    Russian & happy     & 0.28 & 0.43 & -- \\
            & surprised & 0.04 & 0.39 & 0.42 \\
    \bottomrule
  \end{tabular}
\end{table}

\paragraph{Emotion.}
In Kazakh and partly in Russian the model now takes the emotion from the
words, and an optional mark pushes it further (\cref{tab:emotion}). Where the data is thin,
the effect is missing. Kazakh surprise and Russian anger and fear stay near
zero, and Russian sadness does not change; the Russian set has only minutes
of anger and fear. In English the classifier already gave happy and sad
lines about 1.0 in version 1.2, and the other emotions stay near zero.

\paragraph{Questions.}
A Russian question now ends 2.9 semitones higher than the same words as a
statement; in version 1.2 it ended 0.8 lower. Still, only 28\,\% of the
Russian questions rise by more than 1.5 semitones. Kazakh and English
questions already rose and change little (2.9 to 2.6 and 2.6 to 2.3).

\paragraph{Cost to the rest.}
Without a mark UTMOS falls by 0.03 to 0.07. WER falls in Kazakh (0.132 to
0.119) and Russian (0.025 to 0.020) and rises in English (0.003 to 0.014).
English inserts fewer fillers at level~1 (6.2 per 100 words, from 8.4). On
the cc lines median WER is 0.111 in Kazakh and 0 in Russian and English,
and speed on an A10G is about the same (real-time factor 0.75, first audio
after 0.46\,s).

\subsection{Voices and cloning}
\label{sec:voices}

Voice hold is the WavLM cosine \citep{chen2022wavlm} of an output to its
preset; cloning similarity (SIM) uses a different embedder, ECAPA
\citep{desplanques2020ecapa}, so the two scales are not comparable.

\paragraph{Built-in invented voices.}
The model was trained with the voice prompt dropped on a share of the
items, so it can speak with no prompt. It then invents a speaker, a different one for
each random seed. We save the first clip as a preset and use
it as the voice prompt for every later line. We sampled about
\vHuntSeeds{} seeds per language and kept a seed if two further lines
passed a machine check on WER and voice hold
(\vHuntPassKk/\vHuntSeeds{} in Kazakh, \vHuntPassRu/\vHuntSeeds{} in
Russian, \vHuntPassEn/\vHuntSeeds{} in English). The check only shows that a
voice is usable; the first author picked the final voices by ear. With four voices from an earlier round that speak all three
languages, the release ships \vBuiltIn{} built-in voices with both
genders in each language, and one default per language. On the release
model, over \vBuiltInPairs{} voice and language pairs, UTMOS was
\vRelUtmosKk{} in Kazakh, \vRelUtmosRu{} in Russian and \vRelUtmosEn{} in
English, and voice hold \vRelHold. UTMOS ranges in Kazakh and Russian are
only relative (\cref{sec:eval}). Because every built-in voice is
invented, none is a copy of a real person's recording; we did not check
how close each is to the nearest training speaker
(\cref{sec:limitations}).

\paragraph{Voice cloning.}
We measured zero-shot cloning on \vClSpk{} unseen speakers and
\vClClips{} clips per language. A clip of \vClPromptLo--\vClPromptHi\,s
is the voice prompt. SIM is the ECAPA cosine between the clone and a
\emph{different} real utterance of the same speaker; the ceiling is the
same cosine between that utterance and the real prompt. A clone is
accepted when its SIM is above the equal-error-rate threshold on real
recordings of that language. Speakers come from different sources per
language, so differences between languages mix model and recording
conditions.

With a clean prompt the clone is close to the real ceiling in all three
languages (\cref{tab:cloning}): SIM \vClCleanLo--\vClCleanHi{} against
\vClCeilLo--\vClCeilHi, with \vClCleanAccLo--\vClCleanAccHi\,\% accepted.
Prompts degraded like a phone call or a noisy room give SIM
\vClDegLo--\vClDegHi{}; this gap is mostly the channel, since the clone is
\vClAboveLo--\vClAboveHi{} higher than the degraded prompt itself. The
package accepts WAV, MP3, OGG and M4A; a 3--10\,s clip is recommended,
and longer clips are cut to their last 10\,s; an Opus or MP3 voice note gives
\vClPkgAccLo--\vClPkgAccHi\,\% accepted. All cloning numbers are on the
checkpoint before pause tags and own filler takes (\cref{sec:training}),
not on the release, and no listener judged the clones. That a short voice note is enough
to clone a stranger is discussed in \cref{sec:limitations}.

\begin{table}[t]
  \centering
  \caption{Zero-shot cloning of unseen speakers, earlier checkpoint. Each
  cell: ECAPA SIM / accepted (\%) / WER (\%). Real: a real utterance
  against the real prompt (the ceiling).}
  \label{tab:cloning}
  \small
  \setlength{\tabcolsep}{4pt}
  \begin{tabular}{@{}lccc@{}}
    \toprule
    \sffamily Prompt & \sffamily Kazakh & \sffamily Russian & \sffamily English \\
    \midrule
    Real (ceiling)   & 0.71 / 98 / 18.9$^{*}$ & 0.64 / 85 / 10.1 & 0.68 / 95 / 4.6 \\
    \kzrow Clean     & 0.65 / 83 / 8.9  & 0.63 / 90 / 5.0  & 0.64 / 100 / 3.1 \\
    Noisy room       & 0.54 / 50 / 10.0 & 0.51 / 48 / 4.0  & 0.50 / 53 / 4.4 \\
    Phone            & 0.50 / 38 / 12.5 & 0.47 / 35 / 5.5  & 0.49 / 50 / 4.0 \\
    Package, Opus    & 0.652 / 90 / 10.6 & 0.596 / 85 / 5.1 & 0.633 / 95 / 3.7 \\
    \bottomrule
  \end{tabular}

  \smallskip
  {\footnotesize $^{*}$The Kazakh recogniser misreads these real recordings.}
\end{table}

\section{What did not work}
\label{sec:negative}

\paragraph{Online-video Kazakh sounds like a news reader.}
A model trained on our largest Kazakh source, transcribed online-video
speech (\cref{sec:data}), was understandable, but to the first author it sounded like a
television host, not like a person on a call. We trained
Kazakh only on \vPodH\,h of podcast pairs instead. This costs some
accuracy on read Kazakh (WER \vReadWerPod{} against \vReadWerYt{}, by a
recogniser that is weak on Kazakh; \cref{sec:eval}).

\paragraph{A few dozen hours of dialogue overfit.}
Only \vYtDiaH\,h of two-speaker Kazakh dialogue was found in the
online-video set. Repeated many times in the mix, it overfitted at once:
the Kazakh evaluation loss was best at step \vDiaCeBestStep{}
(\vDiaCeBest) and rose to \vDiaCeEnd{} by step \vDiaCeEndStep.

\paragraph{Fewer pairs than expected.}
Training needs a target and a voice prompt from the same speaker. With
targets of 1.5--15\,s we got about \vPairsH\,h of pairs, not the
\vPairsHope\,h we had planned for, because many rows were longer or had
no prompt from the same speaker.

\paragraph{Sampler tuning does not fix WER.}
Lower temperatures produced fully silent takes and did not lower WER, and
top-$k$ sampling left WER the same. The WER gap needed text guidance
(\cref{sec:guidance}).

\paragraph{Preference tuning did not help.}
We tried direct preference optimisation~\citep{rafailov2023dpo} with an
automatic reward built from character error rate, tempo, pauses, voice
similarity and UTMOS. The model learned the pairs and moved the metrics
the reward asked for (Kazakh median WER \vDpoBaseWer{} to \vDpoOneWer), but
it also slowed down and drifted from the voice on long texts, and in blind
picks by the first author the starting model won 8 of 11 Kazakh pairs. A
second reward fitted to these picks gave a model that was not preferred
either (2 to 2 of the pairs judged). Neither model is in the release. The model met our
automatic rewards easily, but the listener did not prefer the result.

\paragraph{Cleaning the training targets.}
The model's targets are Mimi codes \citep{defossez2024moshi}, so an
enhancer's output is coded again before training, and that second coding
costs words. On 60 targets per language, re-coding alone raised Kazakh
WER from 0.474 to 0.615; the best enhancer raised UTMOS over this control
with the smallest WER cost. A model trained further on all targets cleaned
with it did not gain UTMOS, and fillers leaked into speech that asked for
none. We kept the model without cleaned targets.

\paragraph{Laughter.}
We could not teach the model to laugh on request. No spelling of laughter
in the text made the release model laugh (0 of \vLaughTakes{} takes), our
targets hold almost no laughter, and training on \vLaughTrain{} captioned
laughter clips did not teach a laughter tag. By ear, the release sometimes laughs
on its own. We did not count how often, and it cannot be controlled.

\section{Limitations and ethics}
\label{sec:limitations}

\paragraph{Russian and English do not sound natural.}
Listeners rate version 1.2 at 2.26 in Russian and 2.08 in English
(\cref{tab:mos}), although a recogniser understands both. We found this out only after the
release. Until then the first author's ear and automatic measures had decided
every choice of data, checkpoint and voice. The
listening test has no real recordings as an upper reference, does not
compare the manner levels, and does not say which property of the speech
listeners disliked.

\paragraph{We put fillers first and prosody late.}
Up to version 1.2 liveliness meant fillers, pauses and tempo, and the
manner level controls only these; it does not change the spread of pitch or
energy. We assumed that fillers matter most for speech to sound alive. The
listening test does not support this: English has the most fillers and the
lowest rating. Version 1.3 is a first step towards intonation and emotion,
but it learns from acted speech, mostly Kazakh, and changes English little.
No listener has rated it, so we do not know whether it sounds more natural.

\paragraph{Missing comparisons and measurements.}
We have not tested whether the transfer from English helps compared with
training Kazakh and Russian from scratch, and we have not compared
\caesura{} with other Kazakh or Russian systems. Cloning was measured on
an earlier checkpoint, and memory use (VRAM) was not measured on the
release model. Kazakh WER is only comparable within one recogniser, UTMOS
cannot be compared across languages (\cref{sec:eval}), and most benchmark
sets are small, with one take per item, so differences of a few points
may be noise. Teaching Kazakh and Russian also cost some English: on the
release, one package voice reads English at \vEnWerRel\,\% WER against
\vEnWerOld\,\% for the English model at level~1.

\paragraph{Data.}
Apart from the Kazakh podcasts, the training data are publicly available
corpora, described by type and amount only (\cref{sec:data}).

\paragraph{Ethics: cloning ships without safeguards.}
The package clones a voice from a short clip, and it works on
voice notes: a clip of \vClPromptLo--\vClPromptHi\,s from an unseen
speaker is enough, and \vClPkgAccLo--\vClPkgAccHi\,\% of clones from a
voice note or an MP3 passed the speaker-verification threshold
(\cref{sec:voices}). The output carries no watermark. There is no check
that the person whose voice is uploaded has agreed to it. We have not
evaluated misuse, such as impersonation on phone calls or the fooling of
voice authentication, and we provide no detector for our output.

The intended use is synthetic voices for customer-service calls and
assistants in Kazakh and Russian, with the built-in voices or with a
voice whose owner has agreed to its use, and with the listener told that
the speech is synthetic. The built-in voices are invented by the model,
but we did not check how close each one is to the nearest speaker in the
training data. Cloning a person's voice without their consent,
or presenting the output as a real person's speech, is outside the
intended use.

\section{Conclusion}
\label{sec:conclusion}

An English TTS model that learned to talk from conversation can be taught
Kazakh, Russian and mixed Kazakh--Russian speech with a few changes on the
text side and about \rGPUhTotal{} GPU hours of fine-tuning. A recogniser
understands its speech about as well as real recordings in all three
languages, and a phone line costs it about as much as it costs real speech.
The choice of data changed the manner: to the first author's ear, podcast conversation gave
conversational Kazakh and online video did not. Guidance on the text makes
reading accurate at the price of fillers and pauses. Guidance on the manner
level brings back the fillers, and pause tags bring back control over the
pauses. Liveliness learned from the model's own takes works in Kazakh and
Russian, but weakly.

A model can be understood in three languages and sound natural in only one.
Listeners rate the Kazakh a little below the better of the two commercial
systems we tested, and the Russian and English far below it.

We treated fillers as the core of lively speech and came to intonation,
tone and emotion late. Version 1.3 starts on them with a small set of acted
speech. The next model needs prosody and emotion from the start, together
with the fillers; conversational Russian and English data of the kind that
worked for Kazakh; and listening tests before a release.

\paragraph{Availability.}
\begin{itemize}
  \item Inference code (Apache-2.0), tag \texttt{v1.3.0}:
    \url{https://github.com/Manifestro/caesura}; the same version is on
    PyPI as \texttt{caesura-tts} 1.3.0
  \item Kazakh, Russian and English text-to-speech model with
    \vBuiltIn{} built-in voices (Apache-2.0), tag \texttt{v1.3},
    revision \texttt{4d24900}:
    \url{https://huggingface.co/manifestro/caesura-0.6B}
  \item The weights of version 1.2 stay at the same address, tag
    \texttt{v1.2}
  \item Demo: \url{https://studio.manifestro.ai}
  \item The Kazakh podcast data is not released.
\end{itemize}

\bibliographystyle{plainnat}
{\small\bibliography{refs,refs-recipe,refs-eval,refs-control,refs-voices,refs-related,refs-emotion}}

\appendix
\section{Hyperparameters}
\label{app:hparams}

\Cref{tab:hparams} lists the settings that differ from, or are added to,
those of the English model; architecture and pretraining settings are in
\citet{karl2026caesura}.

\begin{table}[h]
  \centering
  \caption{Settings of the multilingual fine-tunes and of inference.}
  \label{tab:hparams}
  \small
  \renewcommand{\arraystretch}{1.15}
  \begin{tabular}{@{}ll@{}}
    \toprule
    \sffamily Setting & \sffamily Value \\
    \midrule
    \multicolumn{2}{@{}l}{\sffamily\itshape\color{kzgrey} Text input} \\
    Vocabulary & GPT-2 BPE \rVocabGPT{} + Cyrillic BPE \rVocabCyr{} + 3 language ids = \rVocabTotal{} \\
    Cyrillic BPE & min.\ frequency 2; alphabet \rLettersRu{} + \rLettersKk{} letters + word-start marker \\
    Text positions & $\leq$\,\rMaxText{} (one used by the language id); longer items dropped \\
    Phonemes & ARPAbet (English), letters (Cyrillic); $\leq$\,\rPhonPerWord{} per word \\
    New text rows & mean of old rows + $\mathcal{N}(0, \rInitNoise^2)$ \\
    New phoneme rows & $\mathcal{N}(0, \sigma^2)$, $\sigma$ = std of old phoneme rows \\
    \multicolumn{2}{@{}l}{\sffamily\itshape\color{kzgrey} Input dropout and augmentation} \\
    Language id & \rPDropLang{} \\
    Text & \rPDropTxt{} \\
    Manner level & \rPDropLvl{} (level 1/2 cut at \rLvlCut{} fillers per 100 words) \\
    Partner context & always dropped \\
    Voice prompt degradation & $p{=}\rPAugPrm{}$ \\
    Pause tags & \rPauseKeep\,\% of labelled pauses; bins 0.12--0.3 / 0.3--0.6 / $\geq$\,0.6\,s \\
    \multicolumn{2}{@{}l}{\sffamily\itshape\color{kzgrey} Sequence and data} \\
    Sequence & $\leq$\,\rSeqLen{} positions; Mimi, first 8 of 32 codebooks, 12.5 frames/s \\
    Targets & 1.5--15\,s (Russian), 1.5--\rTgtMaxPod{}\,s (Kazakh podcasts) \\
    Voice prompt & another clip of the same speaker; middle $\leq$\,8\,s used (Russian, Kazakh) \\
    Validation split & recording held out if CRC-32 of its id is 0 mod \rValMod{} (about 2\,\%) \\
    Period rule & period after every word gap $\geq$\,\rDotGap{}\,s (Kazakh podcasts) \\
    Filler takes & \rFillVoices{} voices or own prompt, 2 takes; \rFillRep{}$\times$ per epoch \\
    Filler take filter & WER $\leq$ \rFillWerKk{} / \rFillWerRu{} / \rFillWerEn{}, UTMOS $\geq$ \rFillUtmosKk{} / \rFillUtmosRu{} / \rFillUtmosEn{} (kk / ru / en) \\
    \multicolumn{2}{@{}l}{\sffamily\itshape\color{kzgrey} Optimisation (all runs)} \\
    Batch & \rBatch{} sequences (16 $\times$ 6 accumulation) \\
    Learning rates & pretrained \rLrBase{}, new \rLrNew{} \\
    Schedule & warm-up \rWarmup{}; flat; linear decay to 0.1$\times$ over last \rDecayFrac\,\% \\
    Regularisation & weight decay \rWD{}, clip \rClip{} \\
    Steps & \rStepsMulti{} (base), \rStepsPause{} (pause tags), \rStepsFill{} (filler takes), \mSteps{} (emotion) \\
    Hardware & one RTX PRO 6000 (96\,GB) per run \\
    GPU hours & \rGPUhMulti{} / \rGPUhPause{} / \rGPUhFill{} / \mGPUh{} (\$\rCostMulti{} / \rCostPause{} / \rCostFill{} / \mCost{})\\
    \multicolumn{2}{@{}l}{\sffamily\itshape\color{kzgrey} Inference (defaults of 1.2 and 1.3)} \\
    Sampling & $T{=}\rTemp{}$, top-$k$ \rTopK{} \\
    Guidance & level \rDefLevel{}, $g_\mathrm{lvl}{=}\rGLvl{}$, $g_\mathrm{txt}{=}\rGTxt{}$ (set by the released weights) (\cref{eq:guidance}) \\
    Pause limit & \rPauseLimit{} silent frames (0.8\,s); no pause markup in the package \\
    \bottomrule
  \end{tabular}
\end{table}

\end{document}